\documentclass{article}
\usepackage[dblblindworkshop,final]{neurips_2026}
\workshoptitle{SLMs for Agentic Systems, Paris, France, 2026}

\usepackage[utf8]{inputenc}
\usepackage[T1]{fontenc}
\usepackage{hyperref}
\usepackage{url}
\usepackage{booktabs}
\usepackage{amsfonts,amsmath,amssymb}
\usepackage{graphicx}
\usepackage{xcolor}
\hypersetup{colorlinks=true,linkcolor=blue!50!black,citecolor=blue!50!black,urlcolor=blue!50!black}

\newcommand{\ngap}{\ensuremath{g_{\mathrm{norm}}}}
\newcommand{\rhobar}{\ensuremath{\bar\rho}}
\newcommand{\keff}{\ensuremath{k_{\mathrm{eff}}}}

\title{Where Zero Coverage Stops Binding:\\
Single-Shot Routing from 0.27B to 4.3B}
\author{%
  Tarun Kumar Sharma\\
  Independent Researcher\\
  \texttt{tarun5986@gmail.com}
}
\date{}

\begin{document}
\maketitle

\begin{abstract}
Routing among small language models is often motivated by the oracle gap: the
accuracy a perfect per-query selector would gain over the best single model in a
fixed pool. We ask what bounds that gain when every model is small. Across 22
instruction-tuned models from 0.27B to 4.3B parameters on four benchmarks, the
binding constraint is \textbf{zero coverage}: items that no pool member answers
correctly. In two-model pools near 0.3B, 43--63\% of items receive no correct
answer from any member in one attempt each; by 4B this falls to 5\% on GSM8K but
remains 22\% on MATH-500. On free-response tasks the normalized oracle gap grows
with scale under every gating regime we test, though its magnitude is sensitive
to which bands are included. It grows because the uncovered set shrinks, not because models
become more complementary: the share of items one model rescues for another
stays roughly flat. We also show that near-chance members can produce large
apparent oracle gaps on multiple-choice tasks, and give a difficulty-aware
permutation test that detects this.
\end{abstract}

\section{Introduction}
\label{sec:intro}
A \emph{pre-answer selector}---a policy that commits to one model per query
before seeing any response---can do no better than the best answer its pool
already contains. We call the difference between that union accuracy and the
best single model's accuracy the \emph{oracle gap}. This bounds single-shot routing; it does \textbf{not} bound
cascades that condition on an earlier response, aggregators that synthesise an
answer none of the members produced, or tool- and retrieval-augmented refinement,
all of which enlarge the candidate set. The question matters for agentic stacks
assembled from sub-billion models, where a router over a fixed pool of on-device
candidates is the cheapest available form of heterogeneity.

Routing benchmarks predominantly evaluate pools of 7B-and-larger models:
LLMRouterBench \cite{llmrouterbench2026} uses 33 mostly-large models, and
SLM-MUX \cite{wang2025slmmux}, whose title concerns small models, reaches its
best configuration with a 24B model paired with a 7B one. Concurrent work audits
the diagnostic itself---\cite{garg2026unsolvability} shows much of reported
unsolvability is an artifact of judging, truncation and format mismatch;
\cite{shihab2026opportunity} gives selection-valid intervals and finds deployable
routers recover only 7.5--14.4\% of a certified gap; \cite{fowler2026frontier}
and \cite{lu2026plateau} report related ceilings. To our knowledge no prior work isolates
fixed-size \emph{all}-sub-billion pools or measures how one-shot zero coverage
moves across scale bands. There is reason to expect it shrinks: small models plausibly fail on
the same hard items, and models sharing a pretrained base share failure modes. In
vision, the VQAv2 numbers in \cite{bugaud2026hiddenclones} imply an ensemble
capturing $4.7\%$ of a $0.64$ normalized ceiling, a combination they do not make.

We find the gap does not collapse, but the evidence does not show increasing
model diversity: it grows mainly because the zero-coverage set contracts, and
what bounds the pool is the 43--63\% of items none of its members answers. What
we found \emph{first}, though, is that the sub-billion regime breaks the
measurement instrument before it tests the hypothesis: two mechanisms manufacture
or destroy apparent complementarity here, in opposite directions, and neither is
visible in the metrics the literature reports.

\paragraph{Contributions.}
\begin{enumerate}\itemsep1pt\parskip0pt
\item \textbf{The ceiling is set by zero coverage} (\S\ref{sec:tiers}, Figure~\ref{fig:zc}). At
  ${\sim}0.3$B, between $43\%$ and $63\%$ of items (depending on benchmark) go
  uncovered by every member of a matched $k{=}2$ pool; by ${\sim}4$B this falls to
  $5.1\%$ on GSM8K but only $21.6\%$ on MATH-500. A logistic-regression router exceeds
  the best fixed member in only 9 of 93 pools, and a
  same-model sample-union oracle exceeds the heterogeneous pool oracle in three
  of four tested cells (\S\ref{sec:variance}).
\item \textbf{A difficulty-aware null for chance-inflated union accuracy}
  (\S\ref{sec:diagnostic}). In a sub-1B GPQA-Diamond pool with no member
  certified above chance, observed union is $0.513$ against a
  difficulty-stratified null of $0.526$ despite a normalized gap of $0.348$: the
  gap survives almost entirely on marginals and difficulty. We are not aware of a
  marginal- and difficulty-preserving null used this way alongside oracle
  accuracy.
\end{enumerate}
Secondarily, generation length and truncation vary sharply among similarly sized
models---8M apart, 14-fold in truncation rate---so parameter count alone does not
order inference cost here (\S\ref{sec:verbosity}).
We do not propose a routing method. Code, correctness matrices and every reported
table are at \url{https://github.com/tarun-ks/zero-coverage-slm}.

\section{Related work}
RouterBench \cite{routerbench2024} establishes a standardised routing benchmark
and oracle baseline; LLMRouterBench \cite{llmrouterbench2026} attributes much of
the remaining gap to persistent model-recall failures. Both operate at 7B+.
\textbf{SLM-MUX} \cite{wang2025slmmux} is the closest prior work: it selects over
a 7B--27B pool (Qwen2.5 7B through Gemma 2 27B and Mixtral 8$\times$7B),
reporting $+4.5$ points on MATH and $+4.3$ on GSM8K for its selected 24B$+$7B
pair. Our contribution is not a better selector but a measurement an order of
magnitude further down, where the phenomenon it exploits is not straightforwardly
present. \cite{zywot2026smallagents} vary 8B/32B orchestrators with 1.7B--32B
sub-agents and find performance driven by orchestrator capacity, not sub-agent
scale.

\cite{chen2026cofailure} formalises the all-models-wrong rate $\beta$ as the
ceiling on any policy returning a member answer and proves that pairwise error
correlation cannot identify it. We do not claim that identity as novel: our
contribution is a fixed-$k$, scale-stratified measurement of $\beta$ in
all-sub-billion pools, with the protocol failures (near-chance members,
truncation) that distort it there. \cite{chen2026routinggap} decomposes the gap,
finds 12--36\% of it is single-draw label noise, and reports lineage-clustered
error correlation, effective pool size and the multiple-choice chance ceiling;
\cite{hu2026oraclegap} decomposes fixed-pool collaboration into recoverable mass,
signal coverage, conditional selection quality and harm. Our question is
complementary: how the zero-coverage boundary itself moves across fixed-size
pools as scale increases. Finally, \cite{belcak2025slm} argues small models
suffice for most agentic invocations and that heterogeneous systems are the
natural architecture; heterogeneity pays only insofar as models fail on different
items, and this paper bounds that premise.

\section{Method}
\label{sec:method}
\paragraph{Hypotheses (pre-specified).} \textbf{H1}: at fixed pool size the
normalized oracle gap increases with scale. \textbf{H2}: matched on best-single
accuracy, error dependence is stronger within a family than across families.

\paragraph{Models.} A 24-model roster of instruction-tuned models from 8
families spanning 0.27B--4.3B parameters in five scale bands, each holding at
least three models from at least three families; 22 produced complete data and
21 survive gating into at least one pool (Appendix~\ref{app:models}). Parameter counts are
measured \texttt{safetensors} totals, not the values in model names, which
systematically understate size: \texttt{Qwen3-0.6B} holds 752M parameters and
\texttt{Qwen3-1.7B} 2.03B. Since scale is the independent variable, name-based
counts would corrupt the regression. Qwen spans all five bands and LFM four, giving four overlapping bands for the
LFM$\times$Qwen ladder (\S\ref{sec:ladders}), though gating leaves too few
\emph{within}-family pools to test H2.

\paragraph{Benchmarks and decoding.} GSM8K \cite{cobbe2021gsm8k} (500 items, stratified by
calculator-annotation count), MATH-500
\cite{hendrycks2021math,lightman2023verify} (500), GPQA-Diamond
\cite{rein2023gpqa} (198, full set) and MMLU \cite{hendrycks2021mmlu} (500,
stratified across all 57 subjects): 1{,}698 items, frozen once by item id with a
recorded hash. Verification is programmatic (Appendix~\ref{app:equiv}); no LLM judge. Decoding is greedy,
seed 0, one sample per item except the variance control of
\S\ref{sec:variance}, with zero-shot prompts identical across families asking for
reasoning then a \verb|\boxed{}| answer. Models with a reasoning mode (Qwen3,
Qwen3.5, SmolLM3) run \emph{non-thinking} so budgets are comparable;
Appendix~\ref{app:verbosity} shows that control is incomplete.

\subsection{Metrics and two structural controls}
\label{sec:metrics}
For a pool of $k$ models, $\mathrm{best}$ is the accuracy of its strongest member
and $\mathrm{oracle}$ the fraction of items at least one member answers
correctly. \textbf{Zero coverage} is $1-\mathrm{oracle}$: the fraction no member
answers. We report the normalized gap $\ngap=(\mathrm{oracle}-\mathrm{best})/
(1-\mathrm{best})$ beside the raw gap. At $k{=}2$ every item falls into one of
three classes --- \emph{anchor-correct} (the best member is right), \emph{rescue}
(it is wrong and the other member is right), and zero coverage --- and the raw gap
equals the rescue mass, so it is the most any selector could gain over the best
member. We also report mean pairwise error correlation $\rhobar$, descriptively,
since it cannot identify zero coverage \cite{chen2026cofailure}, and
$1-\mathrm{capture}=(\mathrm{oracle}-\mathrm{best})/\mathrm{oracle}$, which
normalises by what the pool can reach rather than by the remaining headroom.

Two confounds are controlled structurally. Raw gap depends mechanically on where
a pool sits, so the \textbf{normalized} gap is primary, results are stratified by
benchmark, and the family contrast is matched on best-single accuracy within a
0.03 caliper. Oracle is monotone in $k$, so \textbf{all comparisons use pools of
equal size}, enumerated as subsets within each band with the distribution
reported rather than a single draw.

\subsection{Answer extraction and the two gates}
\label{sec:extraction}
Sub-1B models produce malformed output far more often than 7B models, and if a
model scores poorly because it cannot format an answer rather than because it
cannot solve the problem, extraction failure masquerades as capability failure
and \emph{fabricates} complementarity, since different models fail to format on
different items. We therefore record three outcomes per item
(\texttt{correct}/\texttt{incorrect}/\texttt{unparseable}) via a strict
\verb|\boxed{}| path and a lenient fallback, and run every analysis twice.
\textbf{Every number here scores unparseable as incorrect} --- a deployment
returning nothing has not answered; exclusion is a sensitivity analysis, applied
per pool over its members' shared items (Appendix~\ref{app:unparse}). A pilot on the three
weakest models fixed the template and budgets before the sweep
(Appendix~\ref{app:pilot}); its consequential finding was that \textbf{91\% of
unparseable items were truncations}, not formatting failures, so a generation cut
off before producing an answer is \texttt{unparseable}, never \texttt{incorrect}.

Two gates are applied, both pre-specified. \textbf{Unparseable:} any (model,
benchmark) cell above 15\% unparseable after the lenient path is excluded.
\textbf{Chance:} a one-sided exact binomial test per cell against chance accuracy
($p_0=0.25$ for the four-way benchmarks, $p_0=0$ for free response, where the
gate can therefore exclude only a zero-correct cell and none occurred;
$\alpha=0.05$)
excludes cells not certified above it --- such members produce
near-\emph{maximal} apparent complementarity (\S\ref{sec:diagnostic}), so
leaving them in would manufacture exactly the small-scale gap H1 tests for. The
full test table is computed before gating, so every excluded cell is auditable.

\subsection{Gate sensitivity}
\label{sec:gatesens}
Both gates are necessary and both push the measured curve toward our hypothesis:
the unparseable gate removes weak models' unique solves, and the chance gate
removes chance-level cells, which carry inflated gaps and occur almost only at
small scale. Two filters favouring the claim is the pattern that should invite
suspicion, so we report the H1 slope under all four combinations --- no gates,
either alone, both --- with identical pool enumeration throughout. A \emph{rectangular} variant, dropping an offending model from every benchmark
rather than only the offending cell, biases the same way (Appendix~\ref{app:repro}).

\section{Results}
The main result is in \S\ref{sec:tiers} and Figure~\ref{fig:zc}: zero coverage
falls from 43--63\% near 0.3B to 5\% on GSM8K and 22\% on MATH-500 by 4B, while
rescue mass, all a selector could add over the best member, stays at 6--11\%.
\S\ref{sec:diagnostic}--\ref{sec:measurability} establish when that measurement
can be trusted at this scale, \S\ref{sec:h1} shows the normalized gap grows with
scale for that reason, and \S\ref{sec:variance} asks what decoding and routing
can recover.

\subsection{Oracle gap needs a marginal- and difficulty-aware null}
\label{sec:diagnostic}
On a $c$-way multiple-choice benchmark, $k$ models guessing \emph{independently}
and uniformly give $\mathrm{oracle}=1-(1-1/c)^k$: for $k{=}3$ on four-way items,
57.8\% against a best single model at 25\%, a normalized gap of \textbf{43.8\%}
--- larger than most genuine pools report. Greedy decoding offers no protection:
deterministic answers arbitrary with respect to truth are statistically identical
to guessing for oracle purposes, and pairwise correlation cannot detect it
(\S\ref{sec:metrics}).

We propose instead a \textbf{difficulty-stratified permutation null}
(Appendix~\ref{app:strat}): permuting
each member's correctness vector within leave-one-out difficulty bins preserves
the marginals \emph{and} the shared easy/hard structure, so the excess of
observed union over that null measures error alignment beyond what marginals and
difficulty explain (a global permutation overstates it). It separates the two
cases (Table~\ref{tab:permnull}): on our sub-1B GPQA-Diamond pool observed union
sits $1.3$ points below the stratified-null mean --- just outside the null
interval, so not strictly compatible with it, but far closer than the certified
pools at $3.2$ to $9.2$ points below theirs. A normalized gap of $0.348$
therefore survives almost entirely on marginals and difficulty.

\paragraph{Why this generalises.} RouterBench, LLMRouterBench and SLM-MUX report
oracle or union accuracy with no dependence diagnostic beside it; where
instance-level outcomes are released it can be reconstructed retrospectively
(\cite{chen2026routinggap} and \cite{bugaud2026hiddenclones} do report
correlation analyses; the headroom references do not). We recommend reporting the
zero-coverage rate with an interval, per-member marginals, per-cell above-chance
tests, and a difficulty-preserving dependence null; pairwise correlation belongs
in that list descriptively only. All come from the matrix the union is already
computed from, so the cost is zero.

\subsection{Below 1B, harder benchmarks leave too few eligible models}
\label{sec:measurability}
\begin{figure}[htbp]\centering
\IfFileExists{fig1b_by_format_incorrect_cell.pdf}
  {\includegraphics[width=0.62\linewidth]{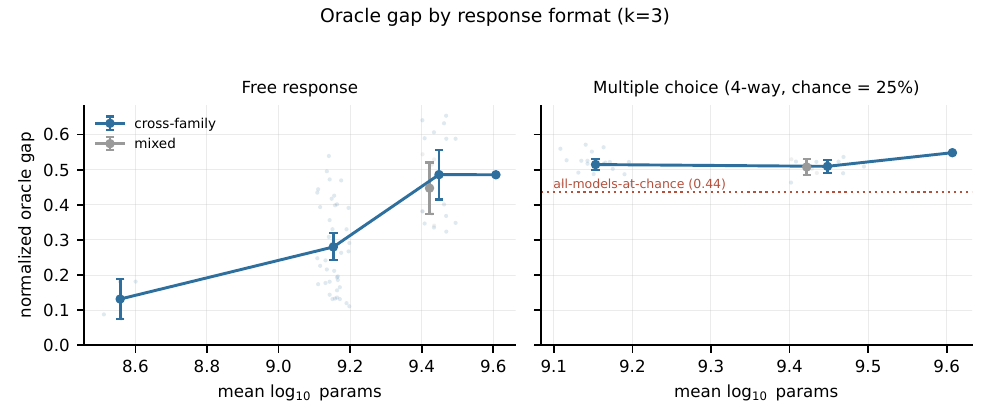}}
  {\fbox{\parbox[c][3.0cm][c]{\linewidth}{\centering(figure unavailable)}}}
\caption{Normalized oracle gap vs mean $\log_{10}$ params, equal-size pools, by
response format. Only the multiple-choice panel admits the chance failure mode of
\S\ref{sec:diagnostic}; the all-at-chance level is drawn for reference.}
\label{fig:main}\end{figure}

The two gates are almost disjoint and both concentrate at the bottom of the
range: the unparseable gate removes MATH-500 cells, the chance gate GPQA-Diamond
and MMLU cells. No free-response cell in our data fails the chance test and multiple choice barely truncates, so
the confounds strike different halves of the suite (Appendix~\ref{app:measurability}). Figure~\ref{fig:main}'s multiple-choice panel
therefore has no points below roughly 1B---precisely the regime this paper is
about---so H1 rests on the free-response benchmarks there. This attrition limits our configuration: below 1B a fixed-$k{=}3$ pool cannot be
formed on those benchmarks, and GPQA-Diamond never reaches two certified models in
any band.

\paragraph{Generation length varies sharply among similarly sized models.}\label{sec:verbosity}
Truncation varies by an order of magnitude between models of near-identical
size---LFM2-350M and SmolLM2-360M are 8M parameters apart and truncate at 2.6\%
and 37.2\% on MATH-500---and across the eight models spanning 0.27--1.0B we detect no association with
parameter count in this eight-model sample ($r=+0.12$, $p=0.77$). Cost depends on tokens produced as well as parameters held, so parameter count
alone does not predict generation behaviour here (Appendix~\ref{app:verbosity}).
This reaches into the headline numbers: excluding unparseable outputs rather than
scoring them wrong lowers MATH-500 zero coverage by up to $21.4$ points and its
${\sim}4$B endpoint from $21.6\%$ to $6.4\%$, band ordering unchanged
(Appendix~\ref{app:unparse}). Our values are therefore \emph{deployable one-shot
coverage under the stated budgets}, not capability conditional on terminating.

\subsection{On free response, the gap grows under every gating regime}
\label{sec:h1}\label{sec:ladders}

\begin{table}[htbp]\centering\footnotesize
\caption{H1 slope ($k=3$ pools) under every gate combination, pooled within
response format. Free response is sign-stable including \emph{ungated}.}
\label{tab:gatesens}
\begin{tabular}{lrrrr}\toprule
& \multicolumn{2}{c}{free response} & \multicolumn{2}{c}{multiple choice} \\
\cmidrule(lr){2-3}\cmidrule(lr){4-5}
regime & slope & 95\% CI & slope & 95\% CI \\\midrule
no gates & $+0.327$ & $[+0.247, +0.405]$ & $-0.028$ & $[-0.109, +0.051]$ \\
unparseable only & $+0.432$ & $[+0.331, +0.590]$ & $+0.101$ & $[+0.045, +0.189]$ \\
chance only & $+0.327$ & $[+0.247, +0.405]$ & $-0.001$ & $[-0.077, +0.058]$ \\
both gates & $+0.432$ & $[+0.331, +0.590]$ & $-0.001$ & $[-0.077, +0.058]$ \\\midrule
sign & \multicolumn{2}{c}{\textbf{STABLE}} & \multicolumn{2}{c}{UNSTABLE} \\
\bottomrule\end{tabular}\end{table}
The slope is positive in every regime, including ungated, so neither filter
manufactures it; no free-response cell in our data fails the chance gate, so
\texttt{chance\_only} equals \texttt{no\_gates} here.
Leave-one-band-out leaves the sign unchanged under every deletion; the rightmost
band contributes least, and the ${\sim}0.3$B and ${\sim}2.5$B bands carry most of
the leverage, in opposite directions (Appendix~\ref{app:leverage}). At $k{=}2$, the
pool size of Figure~\ref{fig:zc} and the ladders, the free-response slope is
positive under all four regimes too ($+0.213$ to $+0.288$, every interval
excluding zero). The $k{=}2$ multiple-choice slope is also positive in all four,
excluding zero in the three gated ones, but once the chance gate applies it rests
on MMLU alone, with a single pool in each sub-1B band
(Table~\ref{tab:k2slopes}).

Selecting the empirical best member on the same items biases the baseline upward.
Cross-fitting the anchor---chosen on one half of the items, scored on the
other---moves the gap by at most $+0.016$ and never reverses a sign
(Appendix~\ref{app:crossfit}). That control runs at $k{=}2$, not the $k{=}3$ of
the headline, so it bounds the winner's curse only where pools are smallest.

Pooling does not hold family composition fixed, so we treat as primary the
\emph{family-matched ladders} of Table~\ref{tab:ladders}, which fix a family pair
and vary only scale. Two exist here and \emph{neither was pre-specified}, the
analysis having followed the composition confound; we report both and treat
agreement as the evidence. Gemma forms none, its small models being gated out on
\emph{different} benchmarks at different bands. The pooled slopes are the larger
($+0.432$ against $+0.281$ and $+0.375$): \textbf{the stronger number is the less
trustworthy one}.

\begin{table}[htbp]\centering\footnotesize
\caption{Matched-ladder slopes vs $\log_{10}$ params at $k{=}2$, bootstrapped
over items (intervals in Appendix~\ref{app:ladderci}); \textbf{bold} excludes zero. LFM$\times$Qwen spans four bands
(0.27--2.6B), SmolLM$\times$Qwen three on GSM8K only, so MATH-500 and MMLU are
single-ladder. These are $k{=}2$, not the $k{=}3$ of Table~\ref{tab:gatesens}:
holding a family \emph{pair} fixed across bands admits only two models per band.}
\label{tab:ladders}
\begin{tabular}{llccc}\toprule
benchmark & ladder & $\ngap$ & $\rhobar$ & $1-$capture \\\midrule
GSM8K & LFM$\times$Qwen & \textbf{+0.281} & +0.071 & \textbf{$-$0.095} \\
      & SmolLM$\times$Qwen & \textbf{+0.375} & \textbf{+0.347} & +0.025 \\
MATH-500 & LFM$\times$Qwen & \textbf{+0.174} & +0.132 & \textbf{$-$0.080} \\
MMLU & LFM$\times$Qwen & \textbf{+0.113} & \textbf{+0.225} & \textbf{$-$0.220} \\
\bottomrule\end{tabular}\end{table}

$\ngap$ rises and replicates, with CIs excluding zero on every benchmark and both
ladders. $\rhobar$ rises unevenly: significant only on MMLU (LFM$\times$Qwen) and
GSM8K (SmolLM$\times$Qwen). $1-$capture \emph{does not replicate} --- negative
throughout one ladder, indistinguishable from zero in the other.
Leave-one-band-out tests dropping a band, not the family pair; only a second
ladder does that.

\paragraph{Does family membership matter?}\label{sec:h2} H2 is \textbf{not
testable with this roster}: after gating only three within-family pools
survive out of 93, all the same Qwen pair at one band, because Qwen3.5's
non-termination is a lineage property. The survivors are thus enriched for cross-family pairs by a
mechanism correlated with family identity, which is what family-matched analysis
assumes away (Appendix~\ref{app:h2}).

\subsection{Where do the failures go?}
\label{sec:tiers}
\begin{figure}[t]\centering
\includegraphics[width=\linewidth]{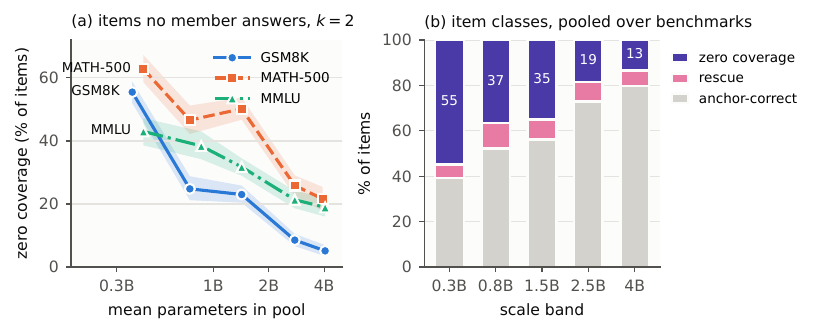}
\caption{\textbf{Zero coverage is what moves with scale.} (a) Fraction of items
no member of a $k{=}2$ pool answers, per benchmark, with 95\% item-bootstrap
intervals; points sit at the mean parameter count of their pools. (b) Every item
in every $k{=}2$ pool falls into one class: the best member is right
(anchor-correct), only the other member is right (rescue), or neither is (zero
coverage). Rescue mass, the most any selector could add over the best member,
stays at 6--11\% while zero coverage falls from 55\% to 13\%. GPQA-Diamond
admits no pool and is omitted. Values: \texttt{zero\_coverage.py};
Appendix~\ref{app:unparse} tabulates (a).}
\label{fig:zc}
\end{figure}
The class decomposition is the same measurement as H1, not independent evidence:
oracle accuracy is identically $1-P(\text{zero-cov})$, so it is the mechanism
behind H1, not a second confirmation.
At matched $k=2$ every item falls into exactly one of three classes, so these
sum to one. Averaged over pools (GSM8K supplies six of the eight at
${\sim}0.3$B), zero coverage falls monotonically from ${\sim}0.3$B to
${\sim}4$B --- $0.548, 0.366, 0.350, 0.186, 0.134$ --- while rescue mass stays
flat ($0.060, 0.111, 0.089, 0.086, 0.069$) and \emph{anchor-correct}
absorbs the difference ($0.392 \to 0.797$).
Item-bootstrap intervals (2000 replicates, recomputing every pool and the pool
average inside each; Figure~\ref{fig:zc}a) run $55.5\%$ [$52.0,58.8$] to $5.1\%$
[$3.5,6.9$] on GSM8K and $62.8\%$ [$58.6,67.2$] to $21.6\%$ [$17.8,25.4$] on
MATH-500; the ${\sim}4$B intervals do not overlap. They are conditional on the fixed roster and
enumeration rule. The gap grows because items become solvable at all, not because the pool's
members diverge: what moves with scale is the one quantity a router cannot
influence.

\subsection{Is it just decoding variance?}
\label{sec:variance}
We compare three arms at matched $k$ on identical items: a same-model union over
$k$ draws of the band's best model at $T{=}0.7$ (the self-consistency setup
\cite{wang2022selfconsistency}, though crediting an item when \emph{any} draw is
correct is not a deployable voting rule), the $k$-model pool sampled once each at
$T{=}0.7$, and the greedy pool. Matching count and temperature is not a pure
diversity ablation --- the same-model arm resamples the band's \emph{best} model
while the pool carries weaker members --- so the comparison is stacked against
the pool, and the pool loses anyway in three of four cells (mean $-0.040$). We
read this as a best-model-resampling comparison rather than an estimate of
diversity's value; three cells use $k{=}2$, so it corroborates rather than
carries the argument. \textbf{Any oracle comparison between a pool and repeated
sampling measures draw count unless $k$ is matched}
(Appendix~\ref{app:variance_full}).

\paragraph{Is zero coverage an artifact of greedy decoding?} On the same four
cells, replacing each member's greedy output with one sample at $T{=}0.7$ leaves
zero coverage unchanged or slightly higher ($0$ to $+5.2$ points), so the floor is
not produced by greedy decoding. More attempts do lower it: five samples from the
band's best model cut zero coverage by $7.0$ to $16.2$ points relative to the
greedy pool, for instance from $62.8\%$ to $46.6\%$ on MATH-500 at ${\sim}0.3$B
(Table~\ref{tab:zcdecode}). Zero coverage is a one-attempt quantity, and extra
attempts move it more than choosing among existing ones.

\paragraph{How much could a better router recover?} At most the rescue mass: at
$k{=}2$ the raw gap \emph{is} the rescue class (\S\ref{sec:metrics}), $6$--$11$
points across bands, while zero-coverage and anchor-correct items are beyond any
selector's reach. A logistic-regression router over MiniLM embeddings recovers
none of it on average, beating the best single model in only 9 of 93 pools and scoring
$0.009$ below it on average. That bounds the tested representation, not the
signal-restricted opportunity \cite{shihab2026opportunity}; a stronger selector
could gain up to the rescue mass, and no more (Appendix~\ref{app:variance_full}).

\section{Limitations}
\label{sec:limitations}
Non-thinking mode only (Appendix~\ref{app:verbosity} shows that control is
incomplete), one prompt template per benchmark, GPQA-Diamond via an ungated
mirror cross-validated against a second (197/198), \texttt{gemma-2-2b} produced
no data, and batched inference is not bit-deterministic. The variance control
covers the two smallest bands and free response only, three of four cells at
$k{=}2$. We measure to 4.3B because a matched ladder is bounded by its smaller
family and LFM stops at 2.6B; only Qwen spans all five bands, so no fixed set of
two or more families covers the full range, and the four-band LFM$\times$Qwen
ladder is the largest family-fixed analysis the roster supports. All four
benchmarks are single-turn question answering; whether zero coverage behaves the
same at each step of a multi-turn agent workload is untested. 

\section{Conclusion}
Below one billion parameters, what bounds single-shot selection over fixed-output
pools is not merely similarity among members: 43--63\% of items receive no
correct candidate at all. By ${\sim}4$B zero coverage is small on GSM8K but
substantial on MATH-500, and where it is high, escalation may pay more than
selection among fixed outputs.

\bibliographystyle{plain}
\bibliography{refs}

\begin{thebibliography}{10}

\bibitem{belcak2025slm}
Peter Belcak, Greg Heinrich, Shizhe Diao, Yonggan Fu, Xin Dong, Saurav
  Muralidharan, Yingyan~Celine Lin, and Pavlo Molchanov.
\newblock Small language models are the future of agentic {AI}.
\newblock {\em arXiv preprint arXiv:2506.02153}, 2025.

\bibitem{bugaud2026hiddenclones}
Zacharie Bugaud.
\newblock Hidden clones: Exposing and fixing family bias in vision-language
  model ensembles.
\newblock {\em arXiv preprint arXiv:2603.17111}, 2026.

\bibitem{chen2026cofailure}
Josef Chen.
\newblock When does combining language models help? a co-failure ceiling on
  routing, voting, and mixture-of-agents across 67 frontier models.
\newblock {\em arXiv preprint arXiv:2606.27288}, 2026.

\bibitem{chen2026routinggap}
Teng-Ruei Chen.
\newblock How much of the routing gap is real? decomposing the router-to-oracle
  gap into reproducible specialist advantage and single-draw label noise.
\newblock {\em arXiv preprint arXiv:2607.03436}, 2026.

\bibitem{cobbe2021gsm8k}
Karl Cobbe, Vineet Kosaraju, Mohammad Bavarian, Mark Chen, Heewoo Jun, Lukasz
  Kaiser, Matthias Plappert, Jerry Tworek, Jacob Hilton, Reiichiro Nakano,
  Christopher Hesse, and John Schulman.
\newblock Training verifiers to solve math word problems.
\newblock {\em arXiv preprint arXiv:2110.14168}, 2021.

\bibitem{fowler2026frontier}
Bradley Fowler, Ryan Smith, Daniel~Thi Graviet, William Myers, Joshua Greaves,
  Narmeen~Fatimah Oozeer, Antía García, Philip Quirke, Amirali Abdullah, Fazl
  Barez, and Shriyash~Kaustubh Upadhyay.
\newblock The capability frontier: Benchmarks miss 82\% of model performance.
\newblock {\em arXiv preprint arXiv:2606.26836}, 2026.

\bibitem{garg2026unsolvability}
Saloni Garg and Amit Sagtani.
\newblock Unsolvability ceiling in multi-llm routing: An empirical study of
  evaluation artifacts.
\newblock {\em arXiv preprint arXiv:2605.07395}, 2026.

\bibitem{hendrycks2021mmlu}
Dan Hendrycks, Collin Burns, Steven Basart, Andy Zou, Mantas Mazeika, Dawn
  Song, and Jacob Steinhardt.
\newblock Measuring massive multitask language understanding.
\newblock {\em arXiv preprint arXiv:2009.03300}, 2021.

\bibitem{hendrycks2021math}
Dan Hendrycks, Collin Burns, Saurav Kadavath, Akul Arora, Steven Basart, Eric
  Tang, Dawn Song, and Jacob Steinhardt.
\newblock Measuring mathematical problem solving with the {MATH} dataset.
\newblock {\em arXiv preprint arXiv:2103.03874}, 2021.

\bibitem{hu2026oraclegap}
Jie Hu.
\newblock Oracle gap and signal fidelity: A fixed-pool diagnostic for test-time
  collaboration.
\newblock {\em arXiv preprint arXiv:2607.17531}, 2026.

\bibitem{routerbench2024}
Qitian~Jason Hu et~al.
\newblock {RouterBench}: A benchmark for multi-{LLM} routing system.
\newblock {\em arXiv preprint arXiv:2403.12031}, 2024.

\bibitem{llmrouterbench2026}
Hao Li, Yiqun Zhang, Zhaoyan Guo, Chenxu Wang, Shengji Tang, Qiaosheng Zhang,
  Yang Chen, Biqing Qi, Peng Ye, Lei Bai, Zhen Wang, and Shuyue Hu.
\newblock {LLMRouterBench}: A massive benchmark and unified framework for {LLM}
  routing.
\newblock In {\em Findings of the Association for Computational Linguistics:
  ACL 2026}, pages 37733--37754, 2026.

\bibitem{lightman2023verify}
Hunter Lightman, Vineet Kosaraju, Yura Burda, Harri Edwards, Bowen Baker, Teddy
  Lee, Jan Leike, John Schulman, Ilya Sutskever, and Karl Cobbe.
\newblock Let's verify step by step.
\newblock {\em arXiv preprint arXiv:2305.20050}, 2023.

\bibitem{lu2026plateau}
Yifan Lu, Qiyue Zhang, Shenrun Zhang, Zhibo Yu, Zhuang Wang, Hanjie Chen, and
  Jiarong Xing.
\newblock The routing plateau: Understanding and breaking the accuracy limits
  of llm routers.
\newblock {\em arXiv preprint arXiv:2606.07587}, 2026.

\bibitem{rein2023gpqa}
David Rein, Betty~Li Hou, Asa~Cooper Stickland, Jackson Petty, Richard~Yuanzhe
  Pang, Julien Dirani, Julian Michael, and Samuel~R. Bowman.
\newblock {GPQA}: A {G}raduate-{L}evel {G}oogle-{P}roof {Q}\&{A} {B}enchmark.
\newblock {\em arXiv preprint arXiv:2311.12022}, 2023.

\bibitem{shihab2026opportunity}
Ibne~Farabi Shihab, Abu Sa-Adat Mohamed Moon-Im~Al Ahsan, and Md~Najmus
  Swaqeeb.
\newblock Opportunity is not realizability: Selection-valid diagnostics for
  multi-llm routing.
\newblock {\em arXiv preprint arXiv:2608.08265}, 2026.

\bibitem{wang2025slmmux}
Chenyu Wang et~al.
\newblock {SLM-MUX}: Orchestrating small language models for reasoning.
\newblock {\em arXiv preprint arXiv:2510.05077}, 2025.

\bibitem{wang2022selfconsistency}
Xuezhi Wang, Jason Wei, Dale Schuurmans, Quoc Le, Ed~Chi, Sharan Narang,
  Aakanksha Chowdhery, and Denny Zhou.
\newblock Self-consistency improves chain of thought reasoning in language
  models.
\newblock {\em arXiv preprint arXiv:2203.11171}, 2022.

\bibitem{wei2022cot}
Jason Wei, Xuezhi Wang, Dale Schuurmans, Maarten Bosma, Brian Ichter, Fei Xia,
  Ed~Chi, Quoc Le, and Denny Zhou.
\newblock Chain-of-thought prompting elicits reasoning in large language
  models.
\newblock {\em arXiv preprint arXiv:2201.11903}, 2022.

\bibitem{zywot2026smallagents}
Agata {\.Z}ywot, Xinyi Chen, Yifei Yuan, Anders S{\o}gaard, and Maarten
  de~Rijke.
\newblock Can small agents collaborate to beat a single large language model?
\newblock {\em arXiv preprint arXiv:2601.11327}, 2026.

\end{thebibliography}

\appendix
\section{The chance confound, measured}
\begin{table}[htbp]\centering\footnotesize
\caption{Permutation nulls ($k=3$, 400 permutations, means over subsets). The
global null destroys item-difficulty structure and overstates the excess; the
stratified null permutes within leave-one-out difficulty bins. The bracketed
interval is the 2.5th--97.5th percentile of the \emph{subset-averaged}
stratified null. Observed union lies below that interval in all four pools, so
none is strictly compatible with conditional independence --- but the chance pool
misses by $1.3$ points where the certified pools miss by $3.2$ to $9.2$.}
\label{tab:permnull}
\begin{tabular}{lrrcr}\toprule
pool & observed & global & stratified [95\%] & excess \\\midrule
sub-1B GPQA-D (none certified above chance) & 0.513 & 0.527 & 0.526 [0.518, 0.534] & $\mathbf{-0.013}$ \\
GSM8K ${\sim}2.5$B (certified) & 0.940 & 0.995 & 0.973 [0.969, 0.975] & $-0.032$ \\
MATH-500 ${\sim}1.5$B (certified) & 0.581 & 0.731 & 0.673 [0.669, 0.678] & $-0.092$ \\
MMLU ${\sim}2.5$B (certified) & 0.846 & 0.958 & 0.908 [0.904, 0.914] & $-0.063$ \\
\bottomrule\end{tabular}\end{table}

\label{app:chance}
The six sub-1B models with complete GPQA-Diamond data, before either gate is
applied. None is certified above chance; observed accuracies cluster around 0.25, yet the pool shows a
normalized gap of 0.348.
\begin{table}[t]\centering\small
\caption{The chance confound, measured \emph{before} gating on the six sub-1B
models with complete GPQA-Diamond data, none certified above chance
($k=3$, averaged over all 20 subsets, 198 items).}
\label{tab:chance}
\begin{tabular}{lrr}\toprule
 & observed & all-at-chance prediction \\\midrule
best single        & 0.254 & 0.250 \\
oracle             & 0.513 & 0.578 \\
normalized gap     & \textbf{0.348} & 0.438 \\
$\bar\rho$         & \textbf{+0.031} & $\approx 0$ \\
$\keff$ (of $k=3$) & \textbf{2.85} & 3.00 \\
\bottomrule\end{tabular}\end{table}

\section{Reproducibility details}
\label{app:repro}
\paragraph{Generation.} MLX 0.31 on a single Apple M4 Max workstation (14 cores,
36\,GB unified memory), \texttt{bfloat16}, no
quantisation. Greedy decoding, seed 0, one sample per item except the variance
control ($T{=}0.7$). Chat templates are applied per model; where a template
rejects a system role the instruction is merged into the first user turn, and
models with a reasoning mode are run with \texttt{enable\_thinking=False}. Batch
size is derived per (model, benchmark) from the model's KV-cache geometry, with
items sorted by prompt length so each batch is sized against its own longest
prompt.
\paragraph{Token budgets.} \texttt{max\_new\_tokens} = gsm8k 768, math500 1536, gpqa\_diamond 1280, mmlu 768. Applied uniformly to every model on that benchmark.
\paragraph{Prompt.} Zero-shot and identical across families. System
message: ``Solve the problem. Reason step by step, and put your final answer in
\texttt{\textbackslash boxed\{\}}.'' For multiple choice: ``\ldots{} then give
the letter of the correct option in \texttt{\textbackslash boxed\{\}}, for
example \texttt{\textbackslash boxed\{C\}}.'' The item text follows verbatim.
\paragraph{Benchmarks.} GSM8K \texttt{openai/gsm8k} (main/test; 500
items stratified by calculator-annotation count); MATH-500
\texttt{HuggingFaceH4/MATH-500} (all 500); GPQA-Diamond via the ungated mirror
\texttt{hendrydong/gpqa\_diamond\_mc} (all 198), cross-validated item-by-item
against \texttt{jinulee-v/gpqa-diamond}; MMLU \texttt{cais/mmlu} (all/test; 500
stratified across 57 subjects). Frozen item sets, SHA-256 (first 16 hex):
\begin{center}\footnotesize\begin{tabular}{ll}\toprule benchmark & digest \\\midrule
\texttt{gpqa\_diamond} & \texttt{e735708276a96971} \\
\texttt{gsm8k} & \texttt{b86d7edf771749c9} \\
\texttt{math500} & \texttt{bbbfc3dfcbfbcbaf} \\
\texttt{mmlu} & \texttt{43ae2c27bbaba1ca} \\
\bottomrule\end{tabular}\end{center}
\paragraph{Router.} \texttt{sentence-transformers/all-MiniLM-L6-v2}
embeddings, normalised; one-vs-rest \texttt{scikit-learn} logistic regression
($C{=}1$, \texttt{max\_iter}$=$2000) trained on a random half of items and
evaluated on the held-out half (seed 0). The member with the highest predicted
probability of being correct is selected per query.
\paragraph{Permutation null.} Each member's correctness vector is
permuted independently across items; 400 permutations per pool, reported values
being permutation means over all $k{=}3$ subsets of the stated pool.
\paragraph{Model revisions.} Pinned commit SHAs (first 12 hex).
\begin{center}\scriptsize\begin{tabular}{ll}\toprule HuggingFace id & revision \\\midrule
\texttt{google/gemma-3-270m-it} & \texttt{ac82b4e82054} \\
\texttt{LiquidAI/LFM2-350M} & \texttt{f37d3f5c8c54} \\
\texttt{HuggingFaceTB/SmolLM2-360M-Instruct} & \texttt{a10cc1512eab} \\
\texttt{Qwen/Qwen2.5-0.5B-Instruct} & \texttt{7ae557604adf} \\
\texttt{LiquidAI/LFM2-700M} & \texttt{86f49fc9a380} \\
\texttt{Qwen/Qwen3-0.6B} & \texttt{c1899de289a0} \\
\texttt{Qwen/Qwen3.5-0.8B} & \texttt{2fc06364715b} \\
\texttt{google/gemma-3-1b-it} & \texttt{dcc83ea841ab} \\
\texttt{LiquidAI/LFM2-1.2B} & \texttt{40f3da0d0164} \\
\texttt{meta-llama/Llama-3.2-1B-Instruct} & \texttt{9213176726f5} \\
\texttt{ibm-granite/granite-4.0-h-1b} & \texttt{d18cca4c121e} \\
\texttt{allenai/OLMo-2-0425-1B-Instruct} & \texttt{48d788eca847} \\
\texttt{Qwen/Qwen2.5-1.5B-Instruct} & \texttt{989aa7980e4c} \\
\texttt{HuggingFaceTB/SmolLM2-1.7B-Instruct} & \texttt{31b70e2e869a} \\
\texttt{Qwen/Qwen3-1.7B} & \texttt{70d244cc86cc} \\
\texttt{Qwen/Qwen3.5-2B} & \texttt{15852e8c1636} \\
\texttt{LiquidAI/LFM2-2.6B} & \texttt{36ed799f7024} \\
\texttt{google/gemma-2-2b-it} & \texttt{299a8560bedf} \\
\texttt{HuggingFaceTB/SmolLM3-3B} & \texttt{a07cc9a04f16} \\
\texttt{Qwen/Qwen2.5-3B-Instruct} & \texttt{aa8e72537993} \\
\texttt{meta-llama/Llama-3.2-3B-Instruct} & \texttt{0cb88a4f764b} \\
\texttt{microsoft/Phi-4-mini-instruct} & \texttt{cfbefacb9925} \\
\texttt{Qwen/Qwen3-4B} & \texttt{1cfa9a720891} \\
\texttt{google/gemma-3-4b-it} & \texttt{093f9f388b31} \\
\bottomrule\end{tabular}\end{center}

\paragraph{Two silent failures.} One model slot (\texttt{gemma-2-2b}) completed
normally while writing no generations, and an early version of pool enumeration
intersected items across all models before subsetting by band, so a single
partially generated model shrank every pool. Neither raised an error. The released
code intersects items per pool, never globally; we also recommend asserting an
expected row count per (model, benchmark) cell at generation time.

\section{Model roster}
\label{app:models}
The 24 roster models below 8B, with measured \texttt{safetensors} parameter
counts (measured rather than taken from model names, which systematically
understate size). Three are excluded from the analyses: \texttt{gemma-2-2b-it}$^\dagger$ produced
no generations (Appendix~\ref{app:repro}), \texttt{Qwen3-0.6B}$^\dagger$
completed only GSM8K and MATH-500, and \texttt{Qwen3.5-0.8B}$^\ddagger$ produced
complete data but is gated out of all four benchmarks for non-termination
(\S\ref{sec:extraction}). Twenty-two models have complete data and 21 contribute
to at least one gated pool. The 8B band was
not run (\S\ref{sec:limitations}).

\begin{center}\small
\begin{tabular}{llrll}\toprule
model & family & params & band & license \\\midrule
\texttt{gemma-3-270m-it} & Gemma & 268M & ${\sim}$0.3B & Gemma ToU \\
\texttt{LFM2-350M} & LFM & 354M & ${\sim}$0.3B & LFM 1.0 \\
\texttt{SmolLM2-360M-Instruct} & SmolLM & 362M & ${\sim}$0.3B & Apache-2.0 \\
\texttt{Qwen2.5-0.5B-Instruct} & Qwen & 494M & ${\sim}$0.3B & Apache-2.0 \\
\texttt{LFM2-700M} & LFM & 742M & ${\sim}$0.8B & LFM 1.0 \\
\texttt{Qwen3-0.6B}$^\dagger$ & Qwen & 752M & ${\sim}$0.8B & Apache-2.0 \\
\texttt{Qwen3.5-0.8B}$^\ddagger$ & Qwen & 873M & ${\sim}$0.8B & Apache-2.0 \\
\texttt{gemma-3-1b-it} & Gemma & 1,000M & ${\sim}$0.8B & Gemma ToU \\
\texttt{LFM2-1.2B} & LFM & 1,170M & ${\sim}$1.5B & LFM 1.0 \\
\texttt{Llama-3.2-1B-Instruct} & Llama & 1,236M & ${\sim}$1.5B & Llama 3.2 \\
\texttt{granite-4.0-h-1b} & Granite & 1,462M & ${\sim}$1.5B & Apache-2.0 \\
\texttt{OLMo-2-0425-1B-Instruct} & OLMo & 1,485M & ${\sim}$1.5B & Apache-2.0 \\
\texttt{Qwen2.5-1.5B-Instruct} & Qwen & 1,544M & ${\sim}$1.5B & Apache-2.0 \\
\texttt{SmolLM2-1.7B-Instruct} & SmolLM & 1,711M & ${\sim}$1.5B & Apache-2.0 \\
\texttt{Qwen3-1.7B} & Qwen & 2,032M & ${\sim}$2.5B & Apache-2.0 \\
\texttt{Qwen3.5-2B} & Qwen & 2,274M & ${\sim}$2.5B & Apache-2.0 \\
\texttt{LFM2-2.6B} & LFM & 2,569M & ${\sim}$2.5B & LFM 1.0 \\
\texttt{gemma-2-2b-it}$^\dagger$ & Gemma & 2,614M & ${\sim}$2.5B & Gemma ToU \\
\texttt{SmolLM3-3B} & SmolLM & 3,075M & ${\sim}$2.5B & Apache-2.0 \\
\texttt{Qwen2.5-3B-Instruct} & Qwen & 3,086M & ${\sim}$2.5B & Qwen Research \\
\texttt{Llama-3.2-3B-Instruct} & Llama & 3,213M & ${\sim}$2.5B & Llama 3.2 \\
\texttt{Phi-4-mini-instruct} & Phi & 3,836M & ${\sim}$4B & MIT \\
\texttt{Qwen3-4B} & Qwen & 4,022M & ${\sim}$4B & Apache-2.0 \\
\texttt{gemma-3-4b-it} & Gemma & 4,300M & ${\sim}$4B & Gemma ToU \\
\bottomrule\end{tabular}

\end{center}

Licenses are taken from each model card (\texttt{configs/licenses.yaml}, retrieved
with \texttt{tools/fetch\_licenses.py}). All use here is non-commercial research
evaluation, which every listed license permits, including the research-only Qwen
Research License covering \texttt{Qwen2.5-3B-Instruct}; no model weights are
redistributed. The benchmarks are GSM8K \cite{cobbe2021gsm8k}, MATH
\cite{hendrycks2021math} and MMLU \cite{hendrycks2021mmlu} under MIT, and
GPQA-Diamond \cite{rein2023gpqa} under CC-BY-4.0; their text is not redistributed,
only item ids and question hashes.

\section{Prompt and budget pilot}
\label{app:pilot}
A pilot on the three weakest models drove two decisions. An earlier custom
answer sentinel made small models emit the answer \emph{before} reasoning,
suppressing the reasoning trace our prompt was intended to elicit
\cite{wei2022cot}; \verb|\boxed{}| matches these models' trained convention and preserves
reasoning-then-answer order. More consequentially, \textbf{91\% of unparseable
items were truncations}: $\Pr[\text{unparseable} \mid \text{truncated}]$ was
54\% on GPQA-Diamond and 46\% on MMLU against 2.7\% and 1.3\% for completed
generations. Budgets were raised accordingly, and a generation cut off before
producing an answer is recorded as \texttt{unparseable}, never as
\texttt{incorrect}: lenient-extracting the last number of a severed derivation
scores noise as capability.

\section{Token cost and verbosity}
\label{app:verbosity}
Truncation rate and median generation length vary by an order of magnitude
between models of essentially identical size (Table~\ref{tab:verbosity}). Across
the eight models spanning 268M--1.0B, truncation is uncorrelated with parameter
count: Pearson $r = +0.12$ ($p = 0.77$), Spearman
$r = +0.12$ ($p = 0.78$).

\begin{table}[t]\centering\small
\caption{Near-identical parameter counts, order-of-magnitude different token
behaviour (MATH-500). }
\label{tab:verbosity}
\begin{tabular}{llrr}\toprule
pair & params & truncation & ratio\\\midrule
LFM2-350M vs SmolLM2-360M & 354M vs 362M (8M apart) & 2.6\% vs 37.2\% & 14$\times$\\
Qwen3-0.6B vs Qwen3.5-0.8B & 752M vs 873M (same band) & 10.2\% vs 99.0\% & 10$\times$\\
\bottomrule\end{tabular}\end{table}

\begin{table}[h]\centering\small
\caption{Median generation length and truncation rate per model on MATH-500
(1536-token budget), ordered by measured parameter count. Generation length is
not ordered by parameter count in this sample: the two non-terminating models
bracket the range at both ends of the scale. Lengths count the returned sequence
including any leading special token, so a fully truncated generation can report
one to three tokens above \texttt{max\_new\_tokens} for some tokenizers (Gemma
reports 1537); truncation follows the pipeline rule used throughout, \texttt{n\_tok} $\geq$ budget $-2$, so a generation stopping one or two tokens short still counts. Both columns regenerate from the released matrix.}
\label{tab:medians}
\begin{tabular}{lrrr}\toprule
model & params & median tokens & truncation\\\midrule
gemma3-270m & 268M & 1537 & 52.6\% \\
lfm2-350m & 354M & 418 & 2.6\% \\
smollm2-360m & 362M & 364 & 37.2\% \\
qwen25-0p5b & 494M & 508 & 11.8\% \\
lfm2-700m & 742M & 427 & 5.6\% \\
qwen3-0p6b & 752M & 461 & 10.2\% \\
qwen35-0p8b & 873M & 1536 & 99.0\% \\
gemma3-1b & 1000M & 670 & 30.6\% \\
lfm2-1p2b & 1170M & 425 & 8.2\% \\
llama32-1b & 1236M & 374 & 10.4\% \\
granite4-1b & 1462M & 551 & 1.2\% \\
olmo2-1b & 1485M & 468 & 11.8\% \\
qwen25-1p5b & 1544M & 470 & 6.2\% \\
smollm2-1p7b & 1711M & 342 & 8.2\% \\
qwen3-1p7b & 2032M & 533 & 13.6\% \\
qwen35-2b & 2274M & 1536 & 97.0\% \\
lfm2-2p6b & 2569M & 487 & 11.8\% \\
smollm3-3b & 3075M & 445 & 3.8\% \\
qwen25-3b & 3086M & 520 & 3.8\% \\
llama32-3b & 3213M & 396 & 8.2\% \\
phi4-mini & 3836M & 391 & 10.0\% \\
qwen3-4b & 4022M & 531 & 14.2\% \\
gemma3-4b & 4300M & 664 & 17.8\% \\
\bottomrule\end{tabular}\end{table}

The efficiency case for small models is usually made in parameters, but serving
cost depends jointly on per-token computation and the number of tokens
generated, and below 1B parameter count does not order the second factor.
Qwen3.5-0.8B emits $3.3\times$ the median tokens of Qwen3-0.6B at comparable
size ($1536$ against $461$) and truncates $10\times$ as often, while scoring
$0.6\%$ against $47.0\%$ on MATH-500. In this sample parameter count does not
order generation length or truncation, so parameters alone are an incomplete
proxy for end-to-end generation cost; it has to be measured.

\paragraph{There is no clean ``thinking off'' state.} Disabling the reasoning
mode removes \emph{tagged} reasoning blocks---we verify 0\% of Qwen3.5-0.8B
generations contain \texttt{<think>}---but it does not remove reasoning. That
model instead produces untagged visible deliberation that second-guesses itself
to the token cap. Models in the pool therefore receive materially different
amounts of test-time compute at the same nominal budget, with nothing marking
it. We report median generation length per model rather
than assuming the control is complete.

\section{The within-family selection effect}
\label{app:h2}
H2 is \textbf{not testable with this roster}, and the reason is a directional
selection effect rather than an accident. After gating, three within-family
pools remain in the entire dataset --- all the same Qwen pair at one band ---
against 90 cross-family. The roster designed such pairs at three bands; gating
removed two of them because Qwen3.5's non-termination (\S\ref{sec:verbosity}) is
a property of that lineage. The surviving pool is therefore enriched for
cross-family pairs by a mechanism correlated with family identity.

This matters beyond our study: family-matched analysis of the kind SLM-MUX
performs assumes within- and cross-family pools can be compared, and below 1B
they often cannot, because family members fail measurability differently and the
failure is itself family-linked.

The induced bias does not contaminate our other results: within-family pools are
$0.00$ of every band except ${\sim}2.5$B ($0.10$), removing them moves any
per-benchmark $\bar\rho$ slope by at most $0.013$, and the matched ladders are cross-family by
construction. In the single available comparison (${\sim}2.5$B, one within-family
pool against nine cross-family), within-family error correlation is higher on all
three benchmarks ($\bar\rho$ $+0.504$ vs $+0.392$ on GSM8K, $+0.550$ vs $+0.484$
on MATH-500, $+0.435$ vs $+0.405$ on MMLU) --- the direction H2 predicts, but from
$n=1$, which is why we report it as a selection effect rather than a test.

\section{Variance control and router details}
\label{app:variance_full}\label{app:variance}
Table~\ref{tab:variance} gives the three arms of \S\ref{sec:variance} at every
sample count; Table~\ref{tab:zcdecode} restates them as zero coverage.

\begin{table}[t]\centering\small
\caption{Three-arm variance control. \textbf{union@$n$} is the same-model sample-union
oracle over $n$ samples of the band's best model; \textbf{pool} is the
temperature-matched $k$-model oracle. The matched comparison is
\textbf{union@$k$} against \textbf{pool}, in bold.}
\label{tab:variance}
\begin{tabular}{llccccccc}\toprule
benchmark & band & $k$ & union@1 & union@2 & union@3 & union@4 & union@5 & pool \\\midrule
GSM8K & ${\sim}0.3$B & 4 & 0.450 & 0.576 & 0.634 & \textbf{0.682} & 0.716 & \textbf{0.568} \\
GSM8K & ${\sim}0.8$B & 2 & 0.582 & \textbf{0.704} & 0.770 & 0.796 & 0.822 & \textbf{0.724} \\
MATH-500 & ${\sim}0.3$B & 2 & 0.268 & \textbf{0.388} & 0.450 & 0.514 & 0.534 & \textbf{0.364} \\
MATH-500 & ${\sim}0.8$B & 2 & 0.472 & \textbf{0.574} & 0.626 & 0.670 & 0.692 & \textbf{0.534} \\
\bottomrule\end{tabular}\end{table}

\begin{table}[h]\centering\small
\caption{Zero coverage (\%) on the variance-control cells under different
decoding, same items. \emph{Greedy pool} is the configuration used throughout;
\emph{one $T{=}0.7$ draw each} replaces every member's output with one sample;
\emph{best $\times n$} is $n$ samples of the band's best model. Pool size $k$
differs by cell, which is why the ${\sim}0.3$B GSM8K value (38.0\%, $k{=}4$) sits
below that band's $k{=}2$ headline of 55.5\%. Values are $1-$oracle from
Table~\ref{tab:variance} and \texttt{variance\_control\_incorrect.csv}.}
\label{tab:zcdecode}
\begin{tabular}{llcrrrr}\toprule
benchmark & band & $k$ & greedy pool & one $T{=}0.7$ draw each & best $\times k$ & best $\times 5$ \\\midrule
GSM8K & ${\sim}0.3$B & 4 & 38.0 & 43.2 & 31.8 & 28.4 \\
GSM8K & ${\sim}0.8$B & 2 & 24.8 & 27.6 & 29.6 & 17.8 \\
MATH-500 & ${\sim}0.3$B & 2 & 62.8 & 63.6 & 61.2 & 46.6 \\
MATH-500 & ${\sim}0.8$B & 2 & 46.6 & 46.6 & 42.6 & 30.8 \\
\bottomrule\end{tabular}\end{table}

\paragraph{Matching $k$ is not optional.} The union@1--union@5 columns show why:
on GSM8K at ${\sim}0.3$B the same-model sample-union oracle rises from 0.450 to 0.716
purely by drawing more samples. In these four tested cells sample count materially affects the comparison, so
\textbf{any oracle comparison between a multi-model pool and repeated sampling is
measuring draw count unless $k$ is matched}. Had
we used $k=5$ throughout, the ${\sim}0.8$B GSM8K cell would have read 0.822
against 0.724 --- a large apparent win for the same-model union --- where the
matched comparison gives 0.704 against 0.724, the single cell the pool wins.

\paragraph{Limits of the control.} It covers the two smallest bands and free
response only, because in those bands the multiple-choice cells retain no model
certified above chance, so their union would be dominated by near-chance
marginals. Three of its four cells use $k{=}2$ and the effect is largest in the
single $k{=}4$ cell; whether the pool's disadvantage narrows or widens with pool
size cannot be answered here, since the bands where larger pools survive gating
are not the bands where the control was run.

\paragraph{Router.}\label{sec:eta} Logistic regression on a MiniLM sentence
embedding, trained on half of each pool's items and evaluated on the other half.
We report raw accuracy beside the normalized capture
$\eta=(\mathrm{router}-\mathrm{best})/(\mathrm{oracle}-\mathrm{best})$, because
$\eta$ is numerically unstable wherever the raw gap is small: across 93 pools its
median is $-0.045$, while mean router accuracy sits $0.009$ below best-single.

\section{Unparseable outputs: primary analysis and sensitivity}
\label{app:unparse}
Every number in the paper scores \texttt{unparseable} as incorrect: a system that
returns no extractable answer has not answered, and this is the
deployment-relevant convention. Excluding those items instead is a sensitivity
analysis. Exclusion is applied \emph{per pool}, over the intersection of items
that pool's members all answered --- never over a global item set, for the reason
in Appendix~\ref{app:repro}.

\begin{table}[h]\centering\small
\caption{Zero coverage at matched $k{=}2$ under both conventions. Exclusion
lowers every estimate, by at most $21.4$ points (MATH-500, ${\sim}1.5$B), because
the items removed are disproportionately ones no member answered. The ordering
across bands is unchanged on all three benchmarks, including the non-monotone
${\sim}0.8$B/${\sim}1.5$B step on MATH-500, which appears under both
conventions.}
\label{tab:unparse}
\begin{tabular}{llrrrrr}\toprule
benchmark & unparseable & ${\sim}0.3$B & ${\sim}0.8$B & ${\sim}1.5$B & ${\sim}2.5$B & ${\sim}4$B \\\midrule
GSM8K & incorrect & 55.5 & 24.8 & 23.0 & 8.5 & 5.1 \\
      & excluded  & 47.2 & 17.9 & 14.6 & 4.1 & 2.3 \\
MATH-500 & incorrect & 62.8 & 46.6 & 50.2 & 25.9 & 21.6 \\
         & excluded  & 45.1 & 25.2 & 31.4 & 10.0 & 6.4 \\
MMLU & incorrect & 43.0 & 38.4 & 31.7 & 21.3 & 18.9 \\
     & excluded  & 41.6 & 35.5 & 28.1 & 18.8 & 15.7 \\
\bottomrule\end{tabular}\end{table}

\section{The difficulty-stratified permutation null}
\label{app:strat}
For a pool of $k$ members over $n$ items with correctness matrix
$W \in \{0,1\}^{n \times k}$, member $j$'s difficulty score for item $i$ is the
mean correctness of the \emph{other} $k-1$ members on that item, so the bin edges
cannot be informed by $j$'s own vector. Scores are cut at equal-frequency
quantiles into $5$ bins; ties fall into the same bin, so bins are uneven and a
bin may be large when many items share a difficulty. No further stratification is
applied --- MMLU is \emph{not} additionally split by subject, which is a
limitation: subject structure inside a difficulty bin is treated as exchangeable.

Each replicate permutes each member's correctness vector independently
\emph{within} its own bins, preserving both the marginals and the difficulty
profile, then records the union. We use $400$ replicates per $k{=}3$ subset,
seeded once at $0$ for the whole run, and report the mean over subsets. Bins with
a single item contribute a fixed value under permutation and are retained. The
global null of Table~\ref{tab:permnull} is the same procedure with one bin.
Implementation: \texttt{permutation\_excess\_stratified} in
\texttt{selection\_valid.py}.

\section{MATH-500 answer equivalence}
\label{app:equiv}
Extraction is the strict last-\verb|\boxed{}| path with brace matching, falling
back to the lenient ladder. Comparison is a cascade, taking the first rule that
fires:
\begin{enumerate}\itemsep0pt
\item \textbf{Numeric.} Both sides stripped of commas, \$, \%, and trailing units
  (\texttt{"1800 meters"} $\to$ $1800$), compared at $|a-b| < 10^{-6}$.
\item \textbf{Normalised string.} Strip \verb|\left|, \verb|\right|,
  \verb|\!|, \verb|\,|, \verb|\;|, \verb|\quad|, \verb|\text|, \verb|\mathrm|,
  \verb|\displaystyle|, dollar signs, whitespace, degree marks; rewrite
  \verb|\frac{a}{b}| as \texttt{(a)/(b)}; drop braces; lowercase. Compare for
  equality.
\item \textbf{Symbolic value.} \texttt{sympy.sympify} with
  \texttt{rational=True} on both normalised forms; if both evaluate to numbers,
  compare at $10^{-6}$.
\item \textbf{Symbolic equivalence.} \texttt{sympy.parsing.latex.parse\_latex} on
  both raw strings, then \texttt{simplify(p - g) == 0}.
\end{enumerate}
Any exception at any stage yields \texttt{False} (scored incorrect), so the
checker is conservative: it can produce false negatives, never false positives
from a parse failure. Multiple-choice items bypass the cascade entirely and match
on the first \texttt{A--D} character. There is no timeout; \texttt{parse\_latex}
is reached only when the three cheaper rules have failed. We did not run a manual
audit of residual false negatives, which is a limitation.

\section{Matched-ladder confidence intervals}
\label{app:ladderci}
Intervals behind Table~\ref{tab:ladders}: $2000$ bootstrap replicates resampling
\emph{items} within each band, percentile method, seed $0$. Slopes are ordinary
least squares of the metric on $\log_{10}$ params across band points, so each
band contributes one point and bands are equally weighted. The metric --- and
with it the best member serving as anchor --- is recomputed inside every
replicate, so anchor selection is bootstrapped rather than fixed. The pair itself
is not: within a band we take the lowest-sorted model of each family, a
deterministic rule chosen before the slopes were fit, so these intervals cover
item sampling and anchor choice but not which pair represents the family.
\begin{table}[h]\centering\small
\caption{Matched-ladder slopes with 95\% item-bootstrap intervals, $k{=}2$.}
\label{tab:ladderci}
\begin{tabular}{llrrc}\toprule
ladder & benchmark & metric & slope & 95\% CI \\\midrule
LFM$\times$Qwen & GSM8K & $\ngap$ & $+0.281$ & [$+0.133$, $+0.420$] \\
 & & $\rhobar$ & $+0.071$ & [$-0.082$, $+0.223$] \\
 & & $1-$capture & $-0.095$ & [$-0.148$, $-0.049$] \\
 & MATH-500 & $\ngap$ & $+0.174$ & [$+0.093$, $+0.255$] \\
 & & $\rhobar$ & $+0.132$ & [$-0.001$, $+0.259$] \\
 & & $1-$capture & $-0.080$ & [$-0.155$, $-0.010$] \\
 & MMLU & $\ngap$ & $+0.113$ & [$+0.015$, $+0.220$] \\
 & & $\rhobar$ & $+0.225$ & [$+0.082$, $+0.371$] \\
 & & $1-$capture & $-0.220$ & [$-0.263$, $-0.143$] \\\midrule
SmolLM$\times$Qwen & GSM8K & $\ngap$ & $+0.375$ & [$+0.254$, $+0.486$] \\
 & & $\rhobar$ & $+0.347$ & [$+0.205$, $+0.494$] \\
 & & $1-$capture & $+0.025$ & [$-0.011$, $+0.056$] \\
\bottomrule\end{tabular}\end{table}

\section{Measurability by band}
\label{app:measurability}
Gate survival per (band, benchmark) cell, with the denominator fixed by the
roster so coverage is never confounded with sweep progress. No free-response cell in our
data fails the chance gate, and multiple-choice cells rarely trigger the
unparseable gate, so the two gates remove nearly disjoint sets of observed
cells.
\begin{table}[t]\centering\small
\caption{Models surviving both gates, out of the models the roster assigns to
each band. Cells with fewer than two survivors admit no pool at all;
GPQA-Diamond admits at most one model at any band: the single ${\sim}2.5$B
survivor clears the above-chance test where its ${\sim}4$B counterparts, being
three models on 198 items, do not.}
\label{tab:measurability}
\begin{tabular}{lcccc}\toprule
band & GSM8K & MATH-500 & MMLU & GPQA-D \\\midrule
${\sim}0.3$B & 4/4 & 2/4 & 2/4 & \textbf{0/4} \\
${\sim}0.8$B & 2/4 & 2/4 & 2/4 & \textbf{0/4} \\
${\sim}1.5$B & 6/6 & 6/6 & 6/6 & \textbf{0/6} \\
${\sim}2.5$B & 5/7 & 5/7 & 5/7 & 1/7 \\
${\sim}4$B & 3/3 & 2/3 & 3/3 & \textbf{0/3} \\
\bottomrule\end{tabular}\end{table}
\section{Cross-fit anchor selection}
\label{app:crossfit}
Naive versus cross-fit normalized gap at $k=2$, averaged over pools. The anchor
is selected on one half of the items and scored on the other, rotated over 200
random splits. Differences run from $-0.00001$ to $+0.016$, and the cross-fit gap
is the \emph{larger} of the two in 14 of 15 cells because the independently
chosen anchor scores marginally lower --- the expected direction once the
winner's curse is removed.

\section{Band leverage on the pooled slope}
\label{app:leverage}
The slope is positive in every regime on free response, including with no
gates applied at all, so neither filter manufactures it. Two internal checks
support the table. \texttt{chance\_only} equals \texttt{no\_gates} exactly,
because no free-response cell in our data fails the chance gate: the entire gate effect there is the unparseable filter. And
leave-one-band-out leaves the sign unchanged under every deletion
($+0.251$ to $+0.350$ ungated), with the \emph{rightmost} band contributing
least ($+0.327 \to +0.336$ when removed) --- a larger slope arriving with a new
endpoint is the pattern that should invite suspicion, and this is its opposite.
Two bands carry most of the leverage, in opposite directions. Removing ${\sim}0.3$B
raises the gated slope from $+0.432$ to $+0.606$, because at that scale the
zero-coverage class is so large that the gap has little room to grow; removing
${\sim}2.5$B lowers it to $+0.259$, and ungated that deletion is the largest
($+0.327 \to +0.251$).

Pooled slopes are, however, larger than the family-matched ladders below
($+0.432$ against $+0.281$ and $+0.375$), because pooling does not hold family
composition fixed. \textbf{The stronger number is the less trustworthy one}; we
treat the ladders as primary and this table as convergent support.

\begin{table}[h]\centering\small
\caption{Pooled H1 slope at $k{=}2$ under every gate combination
(\texttt{gate\_sensitivity.py -{}-k 2}). Free response agrees in sign with $k{=}3$
(Table~\ref{tab:gatesens}). Multiple choice is positive in all four regimes at
$k{=}2$, unlike $k{=}3$; with the chance gate on, it is estimated from MMLU only,
one pool per sub-1B band.}
\label{tab:k2slopes}
\begin{tabular}{lcccc}\toprule
 & \multicolumn{2}{c}{free response} & \multicolumn{2}{c}{multiple choice}\\
\cmidrule(lr){2-3}\cmidrule(lr){4-5}
regime & slope & 95\% CI & slope & 95\% CI \\\midrule
no gates & $+0.213$ & [$+0.143$, $+0.288$] & $+0.029$ & [$-0.035$, $+0.106$] \\
unparseable only & $+0.288$ & [$+0.203$, $+0.391$] & $+0.131$ & [$+0.084$, $+0.189$] \\
chance only & $+0.213$ & [$+0.143$, $+0.288$] & $+0.090$ & [$+0.033$, $+0.162$] \\
both gates & $+0.288$ & [$+0.203$, $+0.391$] & $+0.090$ & [$+0.033$, $+0.162$] \\
\bottomrule\end{tabular}\end{table}

\section*{NeurIPS Paper Checklist}

\begin{enumerate}

\item {\bf Claims}
    \item[] Question: Do the main claims made in the abstract and introduction accurately reflect the paper's contributions and scope?
    \item[] Answer: \answerYes{} 
    \item[] Justification: {The abstract and \S\ref{sec:intro} state the scope explicitly: the bound applies to pre-answer selection over one-shot outputs, not to cascades or aggregators. The headline zero-coverage numbers and the scale trend are reported with the gating regimes and ladders that produce them, and the correlation reversal is labelled suggestive rather than established.}
    \item[] Guidelines:
    \begin{itemize}
        \item The answer \answerNA{} means that the abstract and introduction do not include the claims made in the paper.
        \item The abstract and/or introduction should clearly state the claims made, including the contributions made in the paper and important assumptions and limitations. A \answerNo{} or \answerNA{} answer to this question will not be perceived well by the reviewers. 
        \item The claims made should match theoretical and experimental results, and reflect how much the results can be expected to generalize to other settings. 
        \item It is fine to include aspirational goals as motivation as long as it is clear that these goals are not attained by the paper. 
    \end{itemize}

\item {\bf Limitations}
    \item[] Question: Does the paper discuss the limitations of the work performed by the authors?
    \item[] Answer: \answerYes{} 
    \item[] Justification: {\S\ref{sec:limitations} is a dedicated Limitations section. It states the restricted model range (0.27--4.3B), non-thinking mode only, one prompt template per benchmark, the ungated GPQA-Diamond mirror, one model that produced no data, non-deterministic batched inference, and that the variance control covers only two bands with three of four cells at $k=2$. \S\ref{sec:h2} states that H2 is not testable with this roster.}
    \item[] Guidelines:
    \begin{itemize}
        \item The answer \answerNA{} means that the paper has no limitation while the answer \answerNo{} means that the paper has limitations, but those are not discussed in the paper. 
        \item The authors are encouraged to create a separate ``Limitations'' section in their paper.
        \item The paper should point out any strong assumptions and how robust the results are to violations of these assumptions (e.g., independence assumptions, noiseless settings, model well-specification, asymptotic approximations only holding locally). The authors should reflect on how these assumptions might be violated in practice and what the implications would be.
        \item The authors should reflect on the scope of the claims made, e.g., if the approach was only tested on a few datasets or with a few runs. In general, empirical results often depend on implicit assumptions, which should be articulated.
        \item The authors should reflect on the factors that influence the performance of the approach. For example, a facial recognition algorithm may perform poorly when image resolution is low or images are taken in low lighting. Or a speech-to-text system might not be used reliably to provide closed captions for online lectures because it fails to handle technical jargon.
        \item The authors should discuss the computational efficiency of the proposed algorithms and how they scale with dataset size.
        \item If applicable, the authors should discuss possible limitations of their approach to address problems of privacy and fairness.
        \item While the authors might fear that complete honesty about limitations might be used by reviewers as grounds for rejection, a worse outcome might be that reviewers discover limitations that aren't acknowledged in the paper. The authors should use their best judgment and recognize that individual actions in favor of transparency play an important role in developing norms that preserve the integrity of the community. Reviewers will be specifically instructed to not penalize honesty concerning limitations.
    \end{itemize}

\item {\bf Theory assumptions and proofs}
    \item[] Question: For each theoretical result, does the paper provide the full set of assumptions and a complete (and correct) proof?
    \item[] Answer: \answerNA{} 
    \item[] Justification: {The paper makes no theoretical claims requiring proof. The one algebraic identity used (union accuracy equals $1-P(\text{zero-coverage})$) is stated and verified numerically to $1.7\times10^{-16}$.}
    \item[] Guidelines:
    \begin{itemize}
        \item The answer \answerNA{} means that the paper does not include theoretical results. 
        \item All the theorems, formulas, and proofs in the paper should be numbered and cross-referenced.
        \item All assumptions should be clearly stated or referenced in the statement of any theorems.
        \item The proofs can either appear in the main paper or the supplemental material, but if they appear in the supplemental material, the authors are encouraged to provide a short proof sketch to provide intuition. 
        \item Inversely, any informal proof provided in the core of the paper should be complemented by formal proofs provided in appendix or supplemental material.
        \item Theorems and Lemmas that the proof relies upon should be properly referenced. 
    \end{itemize}

    \item {\bf Experimental result reproducibility}
    \item[] Question: Does the paper fully disclose all the information needed to reproduce the main experimental results of the paper to the extent that it affects the main claims and/or conclusions of the paper (regardless of whether the code and data are provided or not)?
    \item[] Answer: \answerYes{} 
    \item[] Justification: {Appendix~\ref{app:repro} gives frozen item-set SHA-256 digests, pinned model revision SHAs, decoding is greedy with a fixed seed, the per-benchmark token budgets, the prompt template, the inference stack, and the exact GPQA-Diamond mirror identifier, and gate thresholds were pre-specified before the sweep. The canonical GPQA-Diamond source is gated and we did not obtain access; the mirror used is named in Appendix~\ref{app:repro} and cross-validated item-by-item against a second independent mirror (197/198 agreement).}
    \item[] Guidelines:
    \begin{itemize}
        \item The answer \answerNA{} means that the paper does not include experiments.
        \item If the paper includes experiments, a \answerNo{} answer to this question will not be perceived well by the reviewers: Making the paper reproducible is important, regardless of whether the code and data are provided or not.
        \item If the contribution is a dataset and\slash or model, the authors should describe the steps taken to make their results reproducible or verifiable. 
        \item Depending on the contribution, reproducibility can be accomplished in various ways. For example, if the contribution is a novel architecture, describing the architecture fully might suffice, or if the contribution is a specific model and empirical evaluation, it may be necessary to either make it possible for others to replicate the model with the same dataset, or provide access to the model. In general. releasing code and data is often one good way to accomplish this, but reproducibility can also be provided via detailed instructions for how to replicate the results, access to a hosted model (e.g., in the case of a large language model), releasing of a model checkpoint, or other means that are appropriate to the research performed.
        \item While NeurIPS does not require releasing code, the conference does require all submissions to provide some reasonable avenue for reproducibility, which may depend on the nature of the contribution. For example
        \begin{enumerate}
            \item If the contribution is primarily a new algorithm, the paper should make it clear how to reproduce that algorithm.
            \item If the contribution is primarily a new model architecture, the paper should describe the architecture clearly and fully.
            \item If the contribution is a new model (e.g., a large language model), then there should either be a way to access this model for reproducing the results or a way to reproduce the model (e.g., with an open-source dataset or instructions for how to construct the dataset).
            \item We recognize that reproducibility may be tricky in some cases, in which case authors are welcome to describe the particular way they provide for reproducibility. In the case of closed-source models, it may be that access to the model is limited in some way (e.g., to registered users), but it should be possible for other researchers to have some path to reproducing or verifying the results.
        \end{enumerate}
    \end{itemize}

\item {\bf Open access to data and code}
    \item[] Question: Does the paper provide open access to the data and code, with sufficient instructions to faithfully reproduce the main experimental results, as described in supplemental material?
    \item[] Answer: \answerYes{} 
    \item[] Justification: {A supplementary archive accompanies this paper, and the same tree is public at \url{https://github.com/tarun-ks/zero-coverage-slm}. It contains the per-item correctness matrices for all three arms, the full analysis pipeline (gating, pool enumeration, zero coverage with item-bootstrap intervals, permutation nulls including the difficulty-stratified variant, cross-fit anchor selection, matched ladders, gate sensitivity, leave-one-band-out, router baseline), the model roster with measured parameter counts and pinned revision SHAs, the decoding configuration, item manifests with per-question SHA-256 digests, every result table as reported, and a README giving the exact commands. The coverage and routing analyses read the three-valued \texttt{outcome} field; the output-behaviour analyses (Tables~\ref{tab:verbosity}--\ref{tab:medians}) additionally use the supplied \texttt{n\_tok} and \texttt{truncated} fields. Running the README's commands on a clean extraction regenerates 36 of the 39 result tables byte-for-byte. The other three --- the pre-sweep budget pilot and the router baseline --- need the raw generations or the benchmark question text, which are not shipped, so the archive includes their outputs instead. Deliberately excluded and named as such in the README: the 59{,}350 raw generations (size, and they quote benchmark items verbatim), and benchmark item text and answer keys (the \texttt{gold} and \texttt{pred} columns are dropped; no analysis that runs from the archive needs them), not least because GPQA-Diamond ships a canary string to keep its contents out of public corpora. Model weights are public at the pinned revisions.}
    \item[] Guidelines:
    \begin{itemize}
        \item The answer \answerNA{} means that paper does not include experiments requiring code.
        \item Please see the NeurIPS code and data submission guidelines (\url{https://neurips.cc/public/guides/CodeSubmissionPolicy}) for more details.
        \item While we encourage the release of code and data, we understand that this might not be possible, so \answerNo{} is an acceptable answer. Papers cannot be rejected simply for not including code, unless this is central to the contribution (e.g., for a new open-source benchmark).
        \item The instructions should contain the exact command and environment needed to run to reproduce the results. See the NeurIPS code and data submission guidelines (\url{https://neurips.cc/public/guides/CodeSubmissionPolicy}) for more details.
        \item The authors should provide instructions on data access and preparation, including how to access the raw data, preprocessed data, intermediate data, and generated data, etc.
        \item The authors should provide scripts to reproduce all experimental results for the new proposed method and baselines. If only a subset of experiments are reproducible, they should state which ones are omitted from the script and why.
        \item At submission time, to preserve anonymity, the authors should release anonymized versions (if applicable).
        \item Providing as much information as possible in supplemental material (appended to the paper) is recommended, but including URLs to data and code is permitted.
    \end{itemize}

\item {\bf Experimental setting/details}
    \item[] Question: Does the paper specify all the training and test details (e.g., data splits, hyperparameters, how they were chosen, type of optimizer) necessary to understand the results?
    \item[] Answer: \answerYes{} 
    \item[] Justification: {\S\ref{sec:method} gives decoding parameters, token budgets per benchmark, prompt construction, the two gate thresholds, pool-size control, and the caliper for accuracy matching. The router's embedding checkpoint, regularisation and split are given in Appendix~\ref{app:repro}. No model training was performed.}
    \item[] Guidelines:
    \begin{itemize}
        \item The answer \answerNA{} means that the paper does not include experiments.
        \item The experimental setting should be presented in the core of the paper to a level of detail that is necessary to appreciate the results and make sense of them.
        \item The full details can be provided either with the code, in appendix, or as supplemental material.
    \end{itemize}

\item {\bf Experiment statistical significance}
    \item[] Question: Does the paper report error bars suitably and correctly defined or other appropriate information about the statistical significance of the experiments?
    \item[] Answer: \answerYes{} 
    \item[] Justification: {Bootstrap confidence intervals over items are reported for every ladder slope (Appendix~\ref{app:ladderci}, with replicate count, method and seed) and every gate-sensitivity slope (Table~1), and leave-one-band-out is reported for the pooled slope. Zero-coverage endpoint intervals use 2{,}000 percentile item-bootstrap replicates, recomputing every eligible pool and the pool average inside each replicate; ladder intervals additionally reselect the anchor inside each replicate. We state explicitly that all intervals are conditional on the fixed model roster: they cover item sampling and anchor selection, not uncertainty over which model families populate a band, and with four to six band points the effective sample behind each slope is small.}
    \item[] Guidelines:
    \begin{itemize}
        \item The answer \answerNA{} means that the paper does not include experiments.
        \item The authors should answer \answerYes{} if the results are accompanied by error bars, confidence intervals, or statistical significance tests, at least for the experiments that support the main claims of the paper.
        \item The factors of variability that the error bars are capturing should be clearly stated (for example, train/test split, initialization, random drawing of some parameter, or overall run with given experimental conditions).
        \item The method for calculating the error bars should be explained (closed form formula, call to a library function, bootstrap, etc.)
        \item The assumptions made should be given (e.g., Normally distributed errors).
        \item It should be clear whether the error bar is the standard deviation or the standard error of the mean.
        \item It is OK to report 1-sigma error bars, but one should state it. The authors should preferably report a 2-sigma error bar than state that they have a 96\% CI, if the hypothesis of Normality of errors is not verified.
        \item For asymmetric distributions, the authors should be careful not to show in tables or figures symmetric error bars that would yield results that are out of range (e.g., negative error rates).
        \item If error bars are reported in tables or plots, the authors should explain in the text how they were calculated and reference the corresponding figures or tables in the text.
    \end{itemize}

\item {\bf Experiments compute resources}
    \item[] Question: For each experiment, does the paper provide sufficient information on the computer resources (type of compute workers, memory, time of execution) needed to reproduce the experiments?
    \item[] Answer: \answerYes{} 
    \item[] Justification: {All inference ran on one Apple M4 Max workstation (14 cores, 36\,GB unified memory) under MLX 0.31 in \texttt{bfloat16} with no quantisation, as stated in Appendix~\ref{app:repro}. Total generation was 59{,}350 outputs (41{,}350 greedy plus 18{,}000 sampled for the variance control), spanning about 51 hours of elapsed time; per-model wall-clock was not instrumented, and that figure includes idle periods, so it is an upper bound rather than a compute-time measurement. Median generation length per model is in Appendix~\ref{app:verbosity}. No training was performed; the only fitted model is the logistic-regression router of \S\ref{sec:variance}, which trains in seconds on CPU.}
    \item[] Guidelines:
    \begin{itemize}
        \item The answer \answerNA{} means that the paper does not include experiments.
        \item The paper should indicate the type of compute workers CPU or GPU, internal cluster, or cloud provider, including relevant memory and storage.
        \item The paper should provide the amount of compute required for each of the individual experimental runs as well as estimate the total compute. 
        \item The paper should disclose whether the full research project required more compute than the experiments reported in the paper (e.g., preliminary or failed experiments that didn't make it into the paper). 
    \end{itemize}
    
\item {\bf Code of ethics}
    \item[] Question: Does the research conducted in the paper conform, in every respect, with the NeurIPS Code of Ethics \url{https://neurips.cc/public/EthicsGuidelines}?
    \item[] Answer: \answerYes{} 
    \item[] Justification: {The research uses public benchmarks and public model checkpoints, involves no human subjects or personally identifying data, and reports negative and non-replicating results alongside positive ones.}
    \item[] Guidelines:
    \begin{itemize}
        \item The answer \answerNA{} means that the authors have not reviewed the NeurIPS Code of Ethics.
        \item If the authors answer \answerNo, they should explain the special circumstances that require a deviation from the Code of Ethics.
        \item The authors should make sure to preserve anonymity (e.g., if there is a special consideration due to laws or regulations in their jurisdiction).
    \end{itemize}

\item {\bf Broader impacts}
    \item[] Question: Does the paper discuss both potential positive societal impacts and negative societal impacts of the work performed?
    \item[] Answer: \answerYes{} 
    \item[] Justification: {The paper's practical implication is that a simple router realised no measurable gain where pool coverage is low, so effort may be better spent on escalation, tools or extra sampling, which if adopted reduces wasted compute. A possible negative impact is that reporting a ceiling on small-model systems could discourage small-model deployment in resource-constrained settings; we note the ceiling is task-dependent and does not apply to cascades or tool-augmented systems.}
    \item[] Guidelines:
    \begin{itemize}
        \item The answer \answerNA{} means that there is no societal impact of the work performed.
        \item If the authors answer \answerNA{} or \answerNo, they should explain why their work has no societal impact or why the paper does not address societal impact.
        \item Examples of negative societal impacts include potential malicious or unintended uses (e.g., disinformation, generating fake profiles, surveillance), fairness considerations (e.g., deployment of technologies that could make decisions that unfairly impact specific groups), privacy considerations, and security considerations.
        \item The conference expects that many papers will be foundational research and not tied to particular applications, let alone deployments. However, if there is a direct path to any negative applications, the authors should point it out. For example, it is legitimate to point out that an improvement in the quality of generative models could be used to generate Deepfakes for disinformation. On the other hand, it is not needed to point out that a generic algorithm for optimizing neural networks could enable people to train models that generate Deepfakes faster.
        \item The authors should consider possible harms that could arise when the technology is being used as intended and functioning correctly, harms that could arise when the technology is being used as intended but gives incorrect results, and harms following from (intentional or unintentional) misuse of the technology.
        \item If there are negative societal impacts, the authors could also discuss possible mitigation strategies (e.g., gated release of models, providing defenses in addition to attacks, mechanisms for monitoring misuse, mechanisms to monitor how a system learns from feedback over time, improving the efficiency and accessibility of ML).
    \end{itemize}
    
\item {\bf Safeguards}
    \item[] Question: Does the paper describe safeguards that have been put in place for responsible release of data or models that have a high risk for misuse (e.g., pre-trained language models, image generators, or scraped datasets)?
    \item[] Answer: \answerNA{} 
    \item[] Justification: {The paper releases no models or data with a risk of misuse. It evaluates existing public checkpoints on existing public benchmarks.}
    \item[] Guidelines:
    \begin{itemize}
        \item The answer \answerNA{} means that the paper poses no such risks.
        \item Released models that have a high risk for misuse or dual-use should be released with necessary safeguards to allow for controlled use of the model, for example by requiring that users adhere to usage guidelines or restrictions to access the model or implementing safety filters. 
        \item Datasets that have been scraped from the Internet could pose safety risks. The authors should describe how they avoided releasing unsafe images.
        \item We recognize that providing effective safeguards is challenging, and many papers do not require this, but we encourage authors to take this into account and make a best faith effort.
    \end{itemize}

\item {\bf Licenses for existing assets}
    \item[] Question: Are the creators or original owners of assets (e.g., code, data, models), used in the paper, properly credited and are the license and terms of use explicitly mentioned and properly respected?
    \item[] Answer: \answerYes{} 
    \item[] Justification: {Every model is credited by Hugging Face identifier and pinned revision (Appendix~\ref{app:repro}), and Appendix~\ref{app:models} lists each model's license as stated on its model card: Apache-2.0 (12 models), Gemma Terms of Use (4), LFM Open License 1.0 (4), Llama 3.2 Community License (2), MIT (1) and the research-only Qwen Research License (1, Qwen2.5-3B-Instruct). The four benchmarks are cited to their original papers and licensed MIT (GSM8K, MATH, MMLU) and CC-BY-4.0 (GPQA-Diamond). All use is non-commercial research evaluation, which each license permits. No model weights are redistributed, and benchmark text is not redistributed: the released archive carries only item ids and question hashes.}
    \item[] Guidelines:
    \begin{itemize}
        \item The answer \answerNA{} means that the paper does not use existing assets.
        \item The authors should cite the original paper that produced the code package or dataset.
        \item The authors should state which version of the asset is used and, if possible, include a URL.
        \item The name of the license (e.g., CC-BY 4.0) should be included for each asset.
        \item For scraped data from a particular source (e.g., website), the copyright and terms of service of that source should be provided.
        \item If assets are released, the license, copyright information, and terms of use in the package should be provided. For popular datasets, \url{paperswithcode.com/datasets} has curated licenses for some datasets. Their licensing guide can help determine the license of a dataset.
        \item For existing datasets that are re-packaged, both the original license and the license of the derived asset (if it has changed) should be provided.
        \item If this information is not available online, the authors are encouraged to reach out to the asset's creators.
    \end{itemize}

\item {\bf New assets}
    \item[] Question: Are new assets introduced in the paper well documented and is the documentation provided alongside the assets?
    \item[] Answer: \answerYes{} 
    \item[] Justification: {No new datasets or models are introduced: the frozen item sample is a deterministic subset of existing public benchmarks, described in \S\ref{sec:method}. The supplementary archive does release derived assets --- the per-item correctness matrices and the analysis pipeline --- documented in its README, which gives the column-level schema of each matrix, the outcome coding (including that a truncated generation without an extractable answer is \texttt{unparseable} rather than \texttt{incorrect}), the reproduction commands, and an explicit statement of what is excluded and why. The archive is identical to the public repository and identifies the author.}
    \item[] Guidelines:
    \begin{itemize}
        \item The answer \answerNA{} means that the paper does not release new assets.
        \item Researchers should communicate the details of the dataset\slash code\slash model as part of their submissions via structured templates. This includes details about training, license, limitations, etc. 
        \item The paper should discuss whether and how consent was obtained from people whose asset is used.
        \item At submission time, remember to anonymize your assets (if applicable). You can either create an anonymized URL or include an anonymized zip file.
    \end{itemize}

\item {\bf Crowdsourcing and research with human subjects}
    \item[] Question: For crowdsourcing experiments and research with human subjects, does the paper include the full text of instructions given to participants and screenshots, if applicable, as well as details about compensation (if any)? 
    \item[] Answer: \answerNA{} 
    \item[] Justification: {No crowdsourcing and no research with human subjects.}
    \item[] Guidelines:
    \begin{itemize}
        \item The answer \answerNA{} means that the paper does not involve crowdsourcing nor research with human subjects.
        \item Including this information in the supplemental material is fine, but if the main contribution of the paper involves human subjects, then as much detail as possible should be included in the main paper. 
        \item According to the NeurIPS Code of Ethics, workers involved in data collection, curation, or other labor should be paid at least the minimum wage in the country of the data collector. 
    \end{itemize}

\item {\bf Institutional review board (IRB) approvals or equivalent for research with human subjects}
    \item[] Question: Does the paper describe potential risks incurred by study participants, whether such risks were disclosed to the subjects, and whether Institutional Review Board (IRB) approvals (or an equivalent approval/review based on the requirements of your country or institution) were obtained?
    \item[] Answer: \answerNA{} 
    \item[] Justification: {No research with human subjects, so no IRB approval was required.}
    \item[] Guidelines:
    \begin{itemize}
        \item The answer \answerNA{} means that the paper does not involve crowdsourcing nor research with human subjects.
        \item Depending on the country in which research is conducted, IRB approval (or equivalent) may be required for any human subjects research. If you obtained IRB approval, you should clearly state this in the paper. 
        \item We recognize that the procedures for this may vary significantly between institutions and locations, and we expect authors to adhere to the NeurIPS Code of Ethics and the guidelines for their institution. 
        \item For initial submissions, do not include any information that would break anonymity (if applicable), such as the institution conducting the review.
    \end{itemize}

\item {\bf Declaration of LLM usage}
    \item[] Question: Does the paper describe the usage of LLMs if it is an important, original, or non-standard component of the core methods in this research? Note that if the LLM is used only for writing, editing, or formatting purposes and does \emph{not} impact the core methodology, scientific rigor, or originality of the research, declaration is not required.
    \item[] Answer: \answerNA{} 
    \item[] Justification: {Large language models are the object of study, not a component of the research methodology. No LLM was used as a judge, and all verification is programmatic.}
    \item[] Guidelines:
    \begin{itemize}
        \item The answer \answerNA{} means that the core method development in this research does not involve LLMs as any important, original, or non-standard components.
        \item Please refer to our LLM policy in the NeurIPS handbook for what should or should not be described.
    \end{itemize}

\end{enumerate}

\end{document}